\documentclass[11pt,a4paper]{article}
\RequirePackage{fontspec}
\usepackage{acl}
\usepackage{graphicx,booktabs,array,tabularx,placeins,url,float}
\usepackage{needspace}
\usepackage{tikz}
\usepackage{cuted}
\usetikzlibrary{arrows.meta,positioning}

\usepackage[expansion=false]{microtype}
\usepackage{xurl}
\graphicspath{{figures/}}
\newcommand{\paperSubsection}[1]{\subsection{#1}}
\newcommand{\Tstroke}{{\leavevmode\setbox0\hbox{T}\rlap{\hbox to \wd0{\hss\rule[0.32\ht0]{0.55\wd0}{0.07\ht0}\hss}}T}}
\title{Content-Stratified Evaluation of Adapted Neural-Codec TTS for Health Communication in Low Resource Languages}
\author{%
\parbox{0.96\textwidth}{%
\centering\normalfont\normalsize
Okenla AbdulQahhar Abimbola\textsuperscript{1,*}, Adewuyi Thanni\textsuperscript{1}, Adepoju Jeremiah Moyondafoluwa\textsuperscript{1},\\
Oko-Oba Sandra Chioma\textsuperscript{1}, Bayero Azeemat\textsuperscript{1}, Lily Aimas-Love\textsuperscript{1},\\
Achebe Ekene\textsuperscript{1}, Adereni Abiodun\textsuperscript{1}\\[0.35em]
\textsuperscript{1}HelpMum Africa\\
Corresponding author: Okenla AbdulQahhar Abimbola\\
Email: aitech@helpmum.org
}%
}
\begin{document}
\maketitle

\begin{abstract}
We evaluate adapted OuteTTS and Qwen3-TTS for health communication in Hausa, Yoruba, Igbo, and Nigerian Pidgin. The study combines 525 blinded four-outcome pair judgments with 327 individual reviews of 200 content-stratified outputs. OuteTTS led decisive preferences in every language, yet Yoruba listeners judged 35/100 pairs both bad despite choosing OuteTTS in 64/65 decisive comparisons. The stress test identified message concerns in 20/32 date/number outputs and 6/8 clinic-record outputs; reviewer notes documented omissions and unclear clinical terms. Matched Nigerian Pidgin reviews favored OuteTTS naturalness by 0.74 points, while Igbo medical-term ratings favored Qwen3-TTS (3.73 versus 3.18). An exploratory 100-pair recognition check found lower exact recovery for Igbo OuteTTS, with its non-exact responses recorded as uncertainty by one listener. The findings locate content-specific strengths and failures of these adapted systems and show why pair acceptability and targeted fidelity deserve separate reporting.
\end{abstract}

\section{Introduction}

An appointment date, vaccine name, or medicine term can carry the action in a spoken health instruction. A rendition may sound fluent while leaving that detail unclear. Text normalization and pronunciation influence how these terms are realized \cite{sproat2001,sproat2017}; health-communication work emphasizes checking what listeners understand \cite{bickmore2009,schillinger2003}. Nigerian local-language drug-information work already uses TTS in an access pathway \cite{ismail2025}. Evaluating adapted speech for this use therefore calls for both listening judgments and direct checks of the content listeners recover \cite{cooper2025,chiang2023,p85_itu,p800_itu,p808_itu,pine2025,bailly2025}.

Yoruba and Igbo put tonal realization under scrutiny; Nigerian Pidgin brings local expressions and English mixing into the same sentence. Across all four evaluated languages, dates, abbreviations, medicines, and clinic-record fields introduce further content-specific demands \cite{ibrahim2022,ogunremi2024,naijatts2023,afrispeech2023,olusanya2026,thomas2018}. The comparison fixes the source recordings and designated evaluation voice across the two adaptations while examining their behavior on these prompt types \cite{iyanda2017,chiang2023}.

We evaluate language-specific OuteTTS and Qwen3-TTS adaptations through four-outcome pair judgments and content-stratified reviews, with a small source-linked recognition check. Established listening and task-specific intelligibility protocols guide the study \cite{cooper2025,roychowdhury2025}. The central questions are which prompt types attract message and delivery concerns, how model ratings change across those types, and how often a relative preference coexists with poor pair acceptability.

\section{Related work and research gap}

\paperSubsection{African-language synthesis and adaptation}

Building African Voices, BibleTTS, and multilingual speech systems have expanded African-language speech resources \cite{ogayo2022,meyer2022,pratap2024,seamless2025}. Hausa and Yoruba corpora, ÌròyìnSpeech, and NaijaTTS provide language-specific synthesis contexts \cite{ibrahim2022,iyanda2017,ogunremi2024,naijatts2023}. Pidgin transfer, Yoruba tone and accessibility work, and AfriSpeech-200 highlight source-language choice, tone, accent, and clinical vocabulary \cite{strickland2026,moshood2026,olusanya2026,afrispeech2023}. Code-switching and synthetic-voice studies add mixed-language and provenance considerations \cite{derenzi2025,yang2024,thomas2018}.

\paperSubsection{Preference, fidelity, and recognition}

Pairwise quality models estimate preference \cite{shi2025,valentini2022,kayyar2023}, while Wang and Szekely find that naturalness and transcription-based intelligibility can diverge \cite{wang2024}. Listener recruitment, task instructions, and uncertainty reporting affect the meaning of subjective scores \cite{chiang2023,perrotin2023,perrotin2025,kirkland2023,lameris2023,wester2015,taylor2021}. Evaluation overviews and automatic estimators such as MOSNet, VoiceMOS, and UTMOS address listening quality, but named details in an instruction call for direct content checks \cite{bailly2025,varadhan2025,minixhofer2026,lo2019,huang2022,saeki2022}. Common-dataset evaluations and guidance provide procedures for comparable listening tasks \cite{black2005,cooper2025,perrotin2023}. Intelligibility and comprehension tasks use listener responses, including semantically unpredictable sentences in SUS \cite{house1965,wester2016,bickmore2009,benoit1996}; contextual annotations locate changed terms or instructions \cite{pine2025,bamgbose2026,edlund2024}.

Neural TTS spans vocoder-conditioned, non-autoregressive, latent-variable, and codec-language-model approaches \cite{shen2018,ren2021,kim2021,oord2016,casanova2022,chen2025,le2023,qwen3_2026}. Recognition of generated mathematical expressions depends on the expression as well as the synthesizer \cite{roychowdhury2025}; dates, quantities, and treatment names similarly motivate a targeted check in health speech \cite{ismail2025}. Our primary analysis groups individual-output ratings and documented errors by content type.

\section{Systems and training data}

\paperSubsection{Model-selection rationale}

OuteTTS and Qwen3-TTS offer different adaptation paths for the same recorded speakers and prompts. The comparison tests how those paths realize tonal and mixed-language speech alongside numbers, abbreviations, medicines, and clinic-record terms \cite{ibrahim2022,ogunremi2024,naijatts2023,afrispeech2023,olusanya2026}.

OuteTTS supplies a 1B-parameter base with multilingual text handling and short-reference voice conditioning, adapted here through language-specific low-rank updates \cite{outetts_modelcard}. Qwen3-TTS supplies a 1.7B multilingual base with a multi-codebook speech representation and trainable voice tokens \cite{qwen3_2026,qwen3_card2026}. Both use the same project-collected source inventory and designated evaluation speakers. Their differing recipes make the observed comparison one between complete adapted systems.

\paperSubsection{Corpus preparation and split design}

Both models used proprietary, project-collected Echo Speech recordings with frozen train, validation, and test splits. Each language had two training speakers and a shared designated evaluation voice: 147 (Hausa), 102 (Yoruba), 65 (Igbo), and 280 (Nigerian Pidgin). Table~\ref{tab:training-provenance} gives the retained splits and checkpoints. The A/B text was entered by listeners; the balanced review used a separate 25-task inventory per language. Transcript preparation and split controls are specified in Appendix~A.

\begin{table*}[t]
\centering
\setlength{\tabcolsep}{4pt}
\small
\caption{Language-specific training material and selected checkpoints. The two systems reuse the listed source splits. OuteTTS steps are cumulative; Qwen3-TTS steps are within each language run. The golden voice is the designated voice used for the recorded comparison and downstream recognition outputs.}
\label{tab:training-provenance}
\renewcommand{\arraystretch}{1.12}
\begin{tabularx}{0.96\textwidth}{@{}p{0.16\textwidth}p{0.14\textwidth}*{4}{>{\centering\arraybackslash}X}p{0.13\textwidth}p{0.13\textwidth}@{}}
\toprule
Language & Speakers & \shortstack{Golden\\voice} & \shortstack{Train\\items} & Val & Test & OuteTTS step & Qwen step \\
\midrule
Hausa & 147, 173 & 147 & 3,189 & 177 & 177 & 2,900 & 3,000 \\
Yoruba & 97, 102 & 102 & 6,954 & 386 & 386 & 5,700 & 3,000 \\
Igbo & 65, 371 & 65 & 3,672 & 204 & 204 & 3,000 & 3,000 \\
Nigerian Pidgin & 216, 280 & 280 & 4,788 & 266 & 266 & 2,800 & 3,000 \\
\bottomrule
\end{tabularx}
\end{table*}
\paperSubsection{OuteTTS adaptation}

Llama-OuteTTS 1.0 used language-specific rank-32 LoRA adapters and DAC-token targets, conditioned on a 6--10\,s same-speaker training reference \cite{outetts_modelcard}. Checkpoints minimized golden-voice validation continuation loss. Hausa, Igbo, and Nigerian Pidgin trained both speakers in one stage; Yoruba's 5,700-step continuation used a longer, initially single-speaker schedule (Appendix~A).

\paperSubsection{Qwen3-TTS adaptation}

Qwen3-TTS-12Hz-1.7B-Base used a 16-codebook speech tokenizer, trainable speaker tokens, and fine-tuning of the talker and residual code predictor \cite{qwen3_2026,qwen3_card2026}. Its two-voice CustomVoice checkpoints were selected by the mean validation loss of both speakers after 3,000 steps per language. Generation used the same designated evaluation voices with \emph{Auto} language setting, including on code-switched prompts (Appendix~A).

\section{Evaluation design}

\paperSubsection{Tasks and annotators}

The four language rounds combined blinded four-outcome A/B judgments, a fixed content-stratified review, and a small recognition check (Table~\ref{tab:study-coverage}). Separate pools of educated, native-fluent lay reviewers completed each task under compensated project contracts. The A/B rounds assigned three annotators in Hausa and Nigerian Pidgin and two in Yoruba and Igbo; each completed pair received one judgment. Listeners chose the better rendition when one clearly led in overall quality, accuracy, naturalness, and coherence; they chose both good for comparably acceptable renditions and both bad when neither met that standard. A clear relative difference took precedence. Appendix~B reproduces the instructions and comment codes \cite{shi2025,chiang2023}.

The balanced review used the same 25 content tasks in each language, with one output per system per task. Its 327 rating entries covered 200 distinct outputs: 127 had two reviews and 73 had one. Hausa had 27 twice-reviewed outputs, Yoruba and Nigerian Pidgin 50 each, and Igbo none (Appendix~D.3). Reviewers scored accuracy, naturalness, pronunciation, and applicable medical-term fidelity on 1--5 scales and checked dates/numbers categorically. The recognition pilot randomly drew 25 existing A/B pairs per language; one different listener per language reviewed both systems under blinded labels. The A/B prompts, balanced tasks, and recognition subset are described in Appendix~A.

\paperSubsection{Scoring and analysis}

Numerical ratings were averaged within output for descriptive means; matched model contrasts used original reviewer--language--task rows. Low accuracy denotes an output-level mean of 2 or below. Output notes were coded for message issues (omissions, altered terms, numbers, code-switching) and delivery issues (pronunciation, tone, pacing, naturalness, truncation). Within-reviewer model differences use task-cluster bootstrap intervals; a reviewer-aware Gaussian mixed model explores system-by-language and system-by-content terms. Small task clusters, uneven reviewer overlap, and nested assignments make these analyses exploratory. Appendix~D gives the reconciliation rules, formula, resampling scheme, and sensitivity results \cite{field2007}.

\begin{table*}[t]
\centering
\setlength{\tabcolsep}{4pt}
\small
\caption{Evaluation layers and coverage. Each result uses its own unit and denominator.}
\label{tab:study-coverage}
\renewcommand{\arraystretch}{1.13}
\begin{tabularx}{0.94\textwidth}{@{}>{\raggedright\arraybackslash}p{0.15\textwidth}>{\raggedright\arraybackslash}p{0.21\textwidth}>{\raggedright\arraybackslash}p{0.19\textwidth}>{\raggedright\arraybackslash}X@{}}
\toprule
Layer & Material & Counting unit & Coverage and scored outcomes \\
\midrule
Blinded A/B & Two renditions of a listener-entered prompt & One pair judgment & 525 judgments: model preferred, both good, or both bad \\
Individual review & 25 tasks per language; two systems & One review entry; one output for means & 327 entries, 200 outputs: accuracy, naturalness, pronunciation, date/number and medical-term checks \\
Recognition pilot & 25 selected A/B prompt pairs per language & Answered output for each question & 100 pairs, 200 outputs: critical detail and complete message \\
\bottomrule
\end{tabularx}
\end{table*}

\paperSubsection{Exploratory recognition check}

Each recognition listener heard both renditions of 25 source-linked prompts in randomized within-pair order under opaque labels. Each question presented three language-checked substantive choices, consisting of the keyed answer and two distractors, together with a separate uncertainty option. The critical-detail question was answered first, followed by the complete-message question, and the two responses were scored separately. Critical-detail distractors were context-appropriate words or terms from the item key; complete-message distractors were alternative source-like sentences that changed the relevant detail or broader message. The answer order was randomized \cite{roychowdhury2025}. Exact responses use answered-output denominators. Paired sign tests compare discordant answers with Holm adjustment over eight language-by-question comparisons \cite{fagerland2013}. Appendix~A gives item examples and Appendix~C gives the response categories and paired counts.

\section{Results and analysis}

\paperSubsection{A/B preference, pair-level acceptability and feedback}
\begin{table*}[t]
\centering
\setlength{\tabcolsep}{4pt}
\small
\caption{Blinded paired judgments. Four outcome counts sum to all judgments in each row; the final column uses decisive judgments only.}
\label{tab:ab-outcomes}
\renewcommand{\arraystretch}{1.12}
\begin{tabularx}{0.94\textwidth}{@{}l c *{4}{>{\centering\arraybackslash}X} c@{}}
\toprule
Language & All & OuteTTS & Qwen3-TTS & Both good & Both bad & OuteTTS / decisive \\
\midrule
Hausa & 128 & 70 & 34 & 14 & 10 & 70/104 (67.3\%) \\
Yoruba & 100 & 64 & 1 & 0 & 35 & 64/65 (98.5\%) \\
Igbo & 132 & 52 & 28 & 27 & 25 & 52/80 (65.0\%) \\
Nigerian Pidgin & 165 & 74 & 34 & 32 & 25 & 74/108 (68.5\%) \\
\bottomrule
\end{tabularx}
\end{table*}

OuteTTS led decisive comparisons in all four languages (Table~\ref{tab:ab-outcomes}). In Yoruba, 64/65 decisive choices favored OuteTTS, while 35/100 total pairs were judged both bad. These counts describe preference among decisive judgments and joint acceptability across all judgments. Igbo recorded 27/132 both-good pairs, the largest share among the four rounds.

The four-way outcome distribution varied by language ($\chi^2(9)=76.86$, $p<0.001$). OuteTTS decisive shares and 95\% Wilson intervals were 67.3\% (57.8--75.6\%) in Hausa, 98.5\% (91.8--99.7\%) in Yoruba, 65.0\% (54.1--74.5\%) in Igbo, and 68.5\% (59.3--76.5\%) in Nigerian Pidgin \cite{pearson1900,wilson1927}. Repeated judgments by assigned annotators make these descriptive round-level intervals. Across the 1,050 paired-evaluation generations, Qwen3-TTS had a lower mean generation time in every language; its pooled mean was 3.39~s versus 5.81~s for OuteTTS (Appendix~A, Table~\ref{tab:appendix-operational-latency}).

\subsubsection{Observed language-indexed feedback patterns}

The pair comments describe different concerns behind these choices (Appendix~E): Hausa listeners mentioned phonemes and question intonation; Yoruba listeners mentioned cut-off endings and technical terms; Igbo listeners mentioned tone changing meaning despite recognizable words; Nigerian Pidgin listeners mentioned local vocabulary, accent, and timing.

\begin{figure*}[t]
\centering
\includegraphics[width=\textwidth]{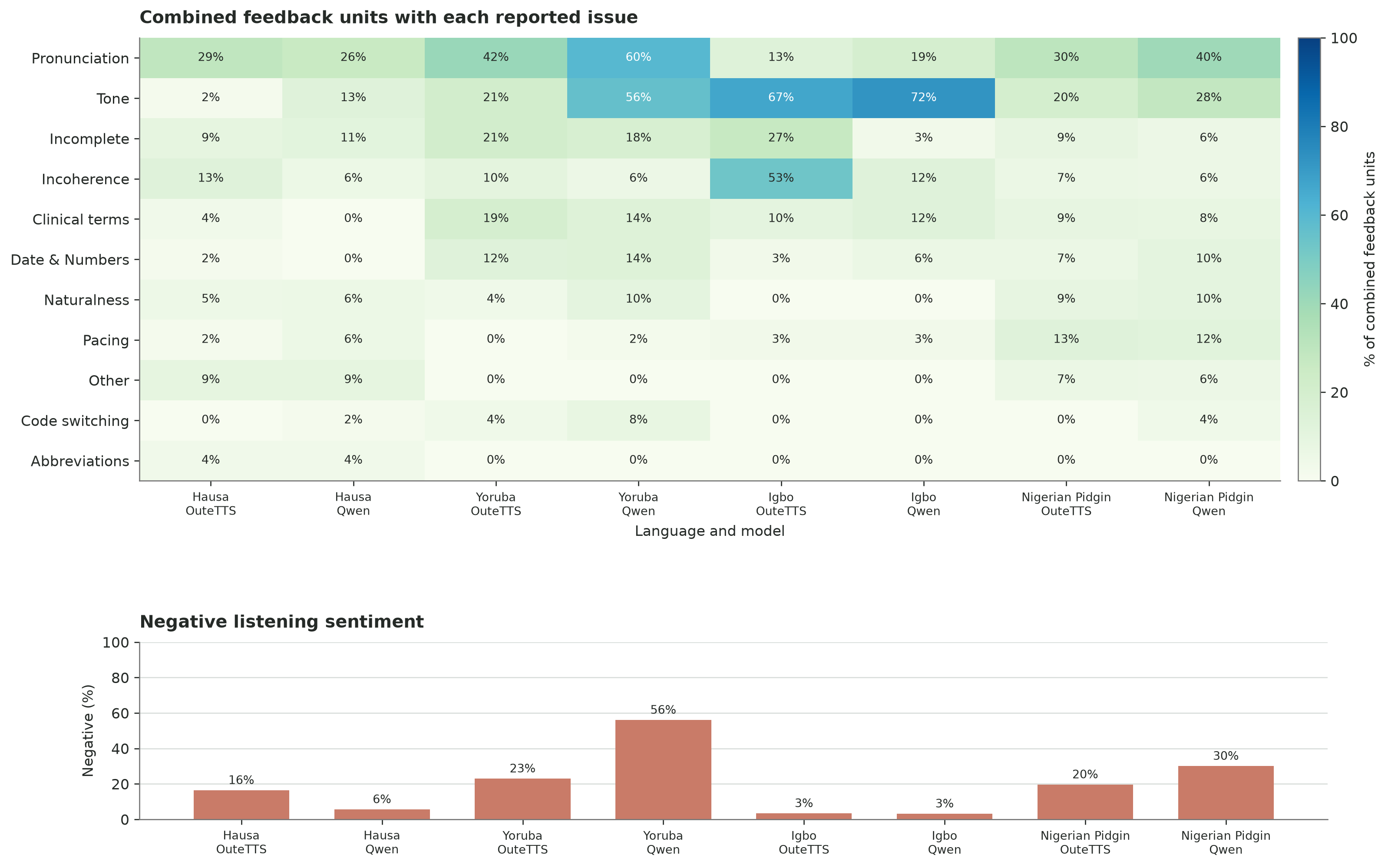}
\caption{Feedback issue profile across languages and systems. The profile combines 165 balanced individual-output note records with 200 structured recovery trials. The language--system columns use denominators $n=55/54$ (Hausa), $48/50$ (Yoruba), $30/32$ (Igbo), and $46/50$ (Nigerian Pidgin), in OuteTTS/Qwen3-TTS order. Sentiment was assigned through an LLM-based review of the recorded feedback, and issue selections are non-exclusive.}
\label{fig:feedback-profile}
\end{figure*}

Across model-attributed output feedback, pronunciation appeared in 124/365 units, tone in 112/365, incomplete delivery in 46/365, and incoherence in 44/365 (Fig.~\ref{fig:feedback-profile}; Appendix~E, Fig.~\ref{fig:feedback-conditions}). One recorded Igbo example described words that sounded individually acceptable while their tonal pattern changed the intended meaning (Appendix~A). These output-level units comprise 165 balanced-review notes and 200 structured recognition trials; the 357 written pair comments are analyzed separately in Appendix~E.

\paperSubsection{Balanced fidelity and observed failure domains}
\begin{table*}[t]
\centering
\setlength{\tabcolsep}{4pt}
\small
\caption{Mean 1–5 scores across 25 distinct outputs per language and model. Repeated ratings of the same audio are averaged before these means; the medical-term applicable $n$ is the number of distinct outputs with a medical-term score after this output-level averaging.}
\label{tab:dimension-means}
\renewcommand{\arraystretch}{1.08}
\begin{tabularx}{0.94\textwidth}{@{}l l *{4}{>{\centering\arraybackslash}X}@{}}
\toprule
Language & System & Accuracy & Naturalness & Pronunciation & \shortstack{Medical term\\(applicable $n$)} \\
\midrule
Hausa & OuteTTS & 3.68 & 3.56 & 3.62 & 4.18 (11) \\
 & Qwen3-TTS & 3.54 & 3.62 & 3.76 & 3.82 (11) \\
Yoruba & OuteTTS & 3.96 & 2.94 & 3.26 & 3.86 (11) \\
 & Qwen3-TTS & 3.88 & 2.62 & 2.82 & 3.95 (11) \\
Igbo & OuteTTS & 3.60 & 2.76 & 3.09 & 3.18 (11) \\
 & Qwen3-TTS & 3.60 & 2.44 & 2.83 & 3.73 (11) \\
Nigerian Pidgin & OuteTTS & 4.02 & 3.62 & 3.82 & 4.23 (11) \\
 & Qwen3-TTS & 4.18 & 2.94 & 3.40 & 4.23 (11) \\
\bottomrule
\end{tabularx}
\end{table*}

Igbo had identical mean sentence-accuracy scores for the two systems (3.60), while Qwen3-TTS scored higher on medical-term fidelity (3.73 versus 3.18; 11 applicable outputs per model; Table~\ref{tab:dimension-means}). Nigerian Pidgin had the reverse split across these dimensions: Qwen3-TTS led accuracy (4.18 versus 4.02), while OuteTTS led naturalness (3.62 versus 2.94). OuteTTS also led Yoruba pronunciation (3.26 versus 2.82). The 11 medical-term tasks per language include maternal health (two), medicines (two), vaccines/abbreviations (three), clinic records (one), and local forms (three). On 109 outputs with two complete general reviews, exact agreement was 42.2\% for accuracy, 32.1\% for naturalness, and 35.8\% for pronunciation (Appendix~D.3). These means summarize the reviewed outputs, while the agreement rates indicate that repeated ratings often differed.

\begin{table}[ht]
\centering
\footnotesize
\caption{Content-stratified reviewer signals across generated outputs. The same output can carry both message and delivery signals; low accuracy denotes an output-level score at or below 2.}
\label{tab:content-signals}
\renewcommand{\arraystretch}{1.08}
\setlength{\tabcolsep}{2pt}
\begin{tabularx}{\columnwidth}{@{}X r r r r@{}}
\toprule
Content stratum & Outputs & Message & Delivery & Low acc. \\
\midrule
Ordinary control & 16 & 0 & 3 & 0 \\
Dates and numbers & 32 & 20 & 8 & 15 \\
Maternal health & 16 & 6 & 5 & 1 \\
Medicines & 16 & 4 & 6 & 2 \\
Vaccines / abbrev. & 24 & 5 & 14 & 1 \\
Clinic record & 8 & 6 & 3 & 4 \\
Code-switch / local & 88 & 22 & 28 & 8 \\
\bottomrule
\end{tabularx}
\end{table}

The stress-test counts differed by content domain (Table~\ref{tab:content-signals}). Dates and numbers drew message concerns in 20/32 outputs and low-accuracy signals in 15/32. Clinic-record fields drew those signals in 6/8 and 4/8 outputs, while vaccines and abbreviations drew delivery concerns in 14/24. The clinic-record result comes from eight outputs, with one output from each language and system combination, so it describes those evaluated records rather than a broader content rate.

Across matched reviews, Igbo OuteTTS scored $+0.82$ above Qwen3-TTS on 11 code-switching/local-form rows, but $-2.00$ on two medicines rows and $-3.00$ on one clinic-record row. Yoruba followed the same directional split, with OuteTTS ahead by $+0.62$ on 13 local-form rows and behind by $-1.75$ on four medicines rows. Across all 46 matched Nigerian Pidgin health-task rows, OuteTTS led naturalness by $+0.74$ points (task-cluster interval about 0.26--1.08). The reviewer-aware sensitivity model found system-by-content interactions for accuracy, naturalness, and pronunciation (each $p<0.001$); Appendix~D.4 reports the fitted summaries. These results indicate that the model contrast changed with content category.

\begin{figure*}[t]
\centering
\includegraphics[width=0.94\textwidth]{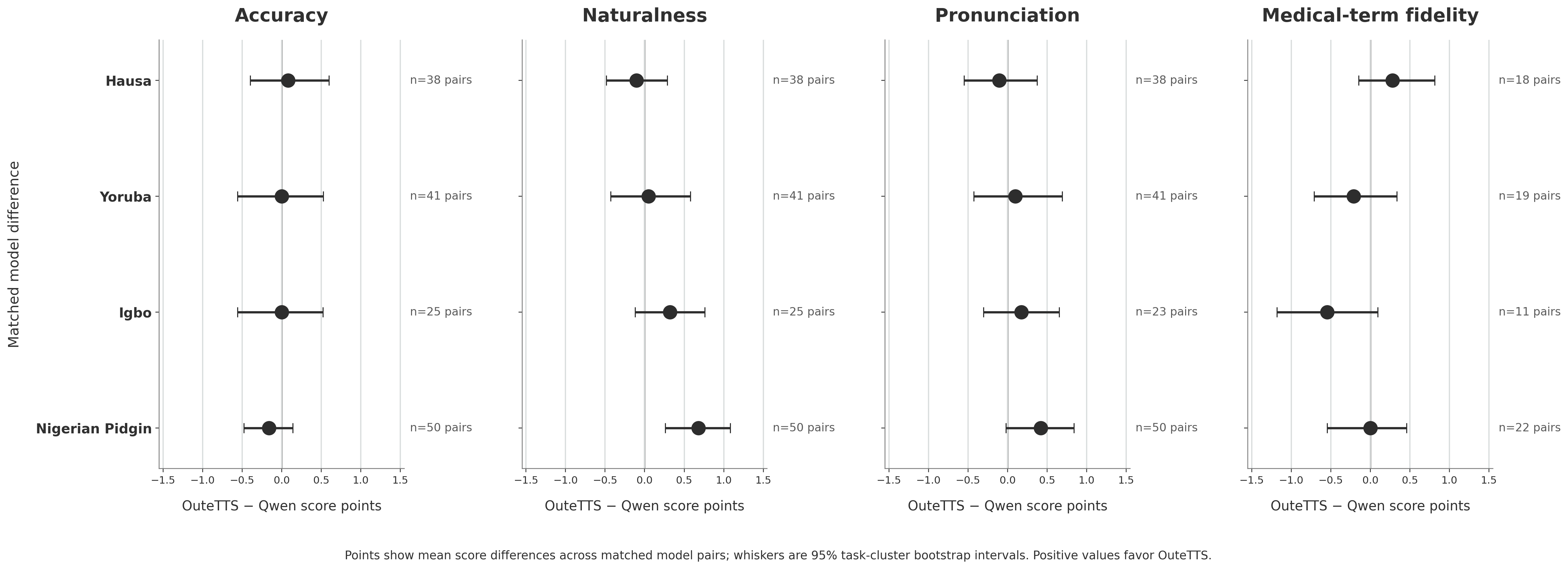}
\caption{Matched differences in reviewer ratings. Panels show accuracy, naturalness, pronunciation, and medical-term fidelity for Hausa, Yoruba, Igbo, and Nigerian Pidgin. Points are mean OuteTTS-minus-Qwen3-TTS differences in score points across rows matched by reviewer, language, and task. Positive values favor OuteTTS; the vertical line marks zero. Whiskers are 95\% task-cluster bootstrap intervals; $n$ gives matched rows with both scores. English controls are excluded.}
\label{fig:matched-model-differences}
\end{figure*}

The Yoruba vaccine notes distinguish a Qwen3-TTS omission of ``type B'' from an OuteTTS realization of ``Rotavirus'' described as unclear or muffled (Appendix~E). The former loses named content; the latter concerns how a clinical term sounded.

\begin{table*}[t]
\centering
\setlength{\tabcolsep}{4pt}
\small
\caption{Exact critical-token and message recovery from blinded existing outputs. Values are correct responses divided by answered outputs; percentages are calculated within the displayed denominator.}
\label{tab:message-recovery}
\renewcommand{\arraystretch}{1.12}
\begin{tabularx}{0.94\textwidth}{@{}l *{4}{>{\centering\arraybackslash}X}@{}}
\toprule
Language & OuteTTS token & Qwen token & OuteTTS message & Qwen message \\
\midrule
Hausa & 21/25 (84.0\%) & 23/24 (95.8\%) & 14/24 (58.3\%) & 22/25 (88.0\%) \\
Yoruba & 24/25 (96.0\%) & 24/25 (96.0\%) & 25/25 (100.0\%) & 24/25 (96.0\%) \\
Igbo & 17/25 (68.0\%) & 25/25 (100.0\%) & 16/25 (64.0\%) & 24/25 (96.0\%) \\
Nigerian Pidgin & 25/25 (100.0\%) & 25/25 (100.0\%) & 22/25 (88.0\%) & 21/25 (84.0\%) \\
\bottomrule
\end{tabularx}
\end{table*}
\paperSubsection{Exploratory recognition pilot}

One listener per language completed recognition on 25 randomly selected source pairs (Table~\ref{tab:message-recovery}). In the Igbo recognition check, Qwen3-TTS yielded 25/25 exact details and 24/25 messages versus 17/25 and 16/25 for OuteTTS. Among the eight Igbo critical-detail pairs in which OuteTTS did not achieve exact recovery, one was judged OuteTTS-preferred, two were judged Qwen3-TTS-preferred, and the remaining five had no decisive winner. The selected pairs therefore did not produce a single preference pattern. The A/B and recognition responses provide separate observations of these prompts. One captures the pair-level judgment, while the other checks whether a named detail was recovered. All eight OuteTTS detail and nine message responses outside the exact category were uncertainty selections by that listener. The paired sign-test gave $p=0.008$ for each Igbo question before adjustment and $p=0.063$ after Holm adjustment across eight comparisons. After adjustment, this pilot does not provide a statistically conclusive difference at the 0.05 level. Within the 25 linked Igbo recognition pairs, six involved maternal-health prompts. Complete-message recovery was 6/6 for Qwen3-TTS and 1/6 for OuteTTS. The listener was uncertain on the remaining five OuteTTS outputs.

Among 71 decisive pairs answered for both systems, the preferred rendition alone gave an exact complete message in 11 and the other rendition alone in four; both were exact in 53 and neither in three (Appendix~C). Among 20 pairs judged both bad, Qwen3-TTS still yielded 19/20 exact complete messages and 20/20 exact details. In these selected pairs, joint acceptability and exact recovery were therefore not the same judgment. Each listener heard both model renditions of a source prompt, and distractor difficulty was not independently calibrated.

\section{Discussion}

\paperSubsection{Content-specific trade-offs}

OuteTTS's Nigerian Pidgin naturalness advantage was largest on local and code-switched tasks ($+1.23$ across 22 matched rows), while Qwen3-TTS led medicines accuracy ($-1.25$ across four rows, OuteTTS minus Qwen3-TTS). Igbo had the same directional split between local forms and medicines. The matched ratings therefore place OuteTTS's advantage in local-form naturalness and Qwen3-TTS's advantage in medicine accuracy. The generation-time contrast in Section~5.1 adds a deployment consideration to these listening results.

The Igbo maternal-health subset makes this distinction concrete. The listener's pair-level judgment and complete-message answer captured different aspects of the same recordings, so both measures are useful when evaluating health-information speech.

\paperSubsection{What the recorded failures show}

The written notes contain four concrete failure patterns. A Yoruba OuteTTS medicines review recorded an omitted \emph{Anti-D immunoglobulin} and a mispronounced \emph{haemoglobin}; a separate Yoruba Qwen3-TTS vaccine review recorded an omitted ``type B.'' Another Yoruba note described a repeated ``ní Nàìjíríà'' and unclear ``COVID-19'' in a numeric prompt. An Igbo numeric prompt containing ``38'' and ``42'' was described as incompletely synthesized (Appendix~A, Table~\ref{tab:recognition-failure-examples}; Appendix~E). The examples cover lost named content, difficult clinical-term realization, repeated material, and incomplete speech. Table~\ref{tab:content-signals} reports the corresponding date/number and clinic-record counts in the fixed stress test.

A separate Igbo A/B note on \emph{Achọrọ m ịga ahịa.} described words that were recognizable individually while the tonal pattern changed perceived meaning (Appendix~A, Table~\ref{tab:recognition-failure-examples}). In another Yoruba comment on a beetroot/iron/folate prompt, neither rendition made the English medical term sufficiently recognizable. These notes connect the aggregate results to tone and code-switching at the utterance level. They do not measure prevalence or isolate an architectural cause, and the adaptations also differed in schedule, checkpoint objective, and language conditioning.

\section{Conclusion}

The four-outcome judgments recorded a clear OuteTTS preference among decisive Yoruba comparisons, with 64/65 choices favoring OuteTTS, alongside 35/100 pairs judged both bad. The balanced review recorded content concerns in dates and numbers, clinic-record fields, vaccines and abbreviations, and named medical terms. Its matched contrasts placed OuteTTS ahead on local-form naturalness in Nigerian Pidgin and Qwen3-TTS ahead on Igbo medical-term fidelity. The notes include omissions such as Anti-D immunoglobulin and type B, unclear Rotavirus and haemoglobin realizations, repeated COVID-19 material, and incomplete digits. Qwen3-TTS also had the lower mean generation time in the paired evaluation (3.39 versus 5.81~s). The recognition task provides a source-linked check of detail and message recovery, with the single-listener design and uncertainty responses defining the scope of that result. Together, the results support content-stratified fidelity checks alongside pair-level preference when adapted speech is intended to carry health information.

\section*{Limitations}

\emph{Exploratory recognition.} One listener per language heard both systems on 25 source pairs. Their response threshold and carryover could affect the result; distractor difficulty was not independently validated, and first-versus-second exposure effects and inter-rater agreement cannot be estimated.

\emph{Sample coverage.} Reviewer overlap varied by language, and some content contrasts use only one to four matched rows. Igbo OuteTTS's non-exact recognition responses were uncertainty selections by the assigned listener. These patterns merit replication across prompts and reviewers.

\emph{Adaptation-pipeline confounding.} The systems shared the source inventory, language splits, and designated golden voice but differed in backbone, conditioning, trainable components, preprocessing, language conditioning, optimization, and training budget. The largest schedule difference was Yoruba: OuteTTS received 5,700 cumulative steps, including a 4,700-step single-speaker phase, while Qwen3-TTS received 3,000 joint steps. The findings therefore characterize complete model-and-training configurations; isolating architecture would require matched schedules, checkpoint objectives, normalization, language conditioning, and ablations.

\emph{Sensitivity-model and bootstrap limits.} The reviewer-aware mixed model and task-cluster bootstrap are sensitivity analyses of the observed 1--5 ratings. The bootstrap has limited resolution with at most 23 health-information task clusters and smaller medical-term subsets, so the primary interpretation rests on output-level means and matched task contrasts.

\emph{Scope of inference.} The findings describe the evaluated prompts, voices, adaptations, and assigned reviewers. Additional voices, repeated listeners per item, and order-stratified analyses would test their generality.

\section*{Ethical and legal considerations}

Educated adult lay reviewers native-fluent in their assigned language participated in separate task pools under project contracts and agreed fair compensation. The internal evaluation used project-generated prompts and synthesized audio, involved no patient records or clinical outcomes, and received no IRB or ethics committee review. Participant agreements governed the handling of recordings and comments; any patient-facing deployment would require a separate privacy and safety assessment \cite{nigeria_dpa2023,ndpc_guidance2025,fda_device_software2022,who_ai_health}.

\clearpage
\appendix
\raggedbottom

\newcommand{\appendixSection}[1]{\Needspace{5\baselineskip}\section{#1}}
\newcommand{\appendixSubsection}[1]{\Needspace{4\baselineskip}\subsection{#1}}

\FloatBarrier
\appendixSection{Prompts, systems, and evaluation sets}

The prompt sets and generation configurations underlying the three evaluation tasks are detailed below.

\appendixSubsection{Prompt inventory and content labels}

Each language used the same 25 task identifiers: two ordinary English controls, four dates/numbers, two maternal-health, two medicines, three vaccines/abbreviations, one clinic-record, and 11 code-switching/local-form tasks. Both systems synthesized each task in each language, yielding 200 outputs across the four rounds.

\FloatBarrier
\appendixSubsection{Checkpoints and generation settings}

Table~\ref{tab:appendix-configurations} identifies the evaluated checkpoints and voices. Both systems used native transcripts. OuteTTS used a language-specific tokenizer and reference package with DAC codec tokens; Qwen3-TTS used the \emph{Auto} language setting and a 12\,Hz, 16-codebook tokenizer. Section~3 details the adaptation recipes.

\FloatBarrier
\begin{table}[!htb]
\centering
\scriptsize
\caption{Evaluated configurations and generation settings.}
\label{tab:appendix-configurations}
\renewcommand{\arraystretch}{1.05}
\begin{tabularx}{\columnwidth}{@{}p{0.22\columnwidth}p{0.21\columnwidth}p{0.18\columnwidth}>{\raggedright\arraybackslash}X@{}}
\toprule
Language & System & Step & Adaptation or voice \\
\midrule
Hausa & OuteTTS & 2,900 & Language-specific LoRA; golden voice 147 \\
Yoruba & OuteTTS & 5,700 & Continued speaker-102 adapter with speaker 97 added; golden voice 102 \\
Igbo & OuteTTS & 3,000 & Language-specific LoRA; golden voice 65 \\
Nigerian Pidgin & OuteTTS & 2,800 & Language-specific LoRA; golden voice 280 \\
Hausa & Qwen3-TTS & 3,000 & Two-speaker CustomVoice; golden voice 147 \\
Yoruba & Qwen3-TTS & 3,000 & Two-speaker CustomVoice; golden voice 102 \\
Igbo & Qwen3-TTS & 3,000 & Two-speaker CustomVoice; golden voice 65 \\
Nigerian Pidgin & Qwen3-TTS & 3,000 & Two-speaker CustomVoice; golden voice 280 \\
\bottomrule
\end{tabularx}
\end{table}

The two systems retained the same source transcript inventory, including native spelling, punctuation, diacritics, code-switching, and medical terms. Related transcripts stayed in the same split across the two speakers. Qwen3-TTS preparation additionally applied Unicode NFC and whitespace normalization, checked audio against that inventory, and converted valid recordings to 24\,kHz mono.

OuteTTS training used LoRA scaling 64, dropout 0.05, BF16, and gradient accumulation over eight single-example batches. A distinct same-speaker recording supplied the 6--10\,s conditioning prefix; the prefix was masked from prediction loss, and the target text and acoustic sequence supplied supervision. Hausa, Igbo, and Nigerian Pidgin trained both speakers in single-stage runs. Yoruba trained speaker 102 alone for 4,700 steps, then continued the selected adapter for 1,000 steps with speaker 97 added. The 5,700-step checkpoint was selected by speaker-102 validation loss. The other selected steps were 2,900 Hausa, 3,000 Igbo, and 2,800 Nigerian Pidgin. Inference used each golden speaker's reviewed training reference with its language-specific tokenizer and DAC codec assets.

Qwen3-TTS initialized two trainable speaker tokens from training-only recordings through its frozen speaker encoder. The talker and residual code predictor were fine-tuned; the first codebook predicted the next frame, with residual prediction loss weighted 0.3. The four runs used BF16, SDPA, batch size one, gradient accumulation eight, learning rate $2\times10^{-6}$, and 3,000 optimizer steps. Checkpoint selection minimized the equally weighted mean validation loss of the two speakers; the language setting was \emph{Auto} in training and generation.

\appendixSubsection{Evaluation-set construction and task separation}

Listeners entered their own A/B comparison text; the two renditions appeared under randomized blinded labels. The 525 completed pairs came from that interface, independent of the training splits in Table~\ref{tab:training-provenance}. The separate balanced stress test used the 25 tasks above.

Recognition drew 25 available model pairs per language at random, without content or outcome stratification. These 100 source pairs retained their A/B judgments; each A/B pair had one judgment. For each source item, the item key supplied three language-checked substantive choices and a separate uncertainty option for both the critical-detail and complete-message questions. The critical-detail question preceded the complete-message question, with randomized answer order. Critical-detail alternatives were context-appropriate words or terms, while complete-message alternatives were source-like sentences that changed the target detail or broader message. The balanced stress test used its own prompt and reviewer allocation.

Table~\ref{tab:recognition-item-examples} reproduces source sentences and answer choices from the Hausa, Yoruba, and Igbo item keys. The Yoruba example asks listeners to distinguish \emph{filariasis} from \emph{malaria} and \emph{pneumonia}; the Igbo example keys \emph{IDA}.

\begin{strip}
\centering
\scriptsize
\refstepcounter{table}\label{tab:recognition-item-examples}
\textbf{Table~\thetable:} Examples from the recognition item key. The keyed answer is marked in italics; the final uncertainty option was available for both questions. These are source-linked study items, not newly constructed examples.\par
\renewcommand{\arraystretch}{1.08}
\begin{tabularx}{0.98\textwidth}{@{}p{0.10\textwidth}X X X@{}}
\toprule
Item & Source sentence & Critical-element choices & Complete-message choices \\
\midrule
Hausa--03 & \emph{zan je asibiti gobe in Allah ya kaimu.} & Key: \emph{asibiti}; distractors: \emph{menene}, \emph{alaikum} & Key: source sentence; distractors: ``Zan je asibiti gobe in ga likita.'' and ``Menene matsalar da ke damunki?'' \\
Yoruba--04 & \emph{Lára àwọn àmì àrun ẹgbà (lymphatic filariasis) lára ọmọdé ni ibà, òtútù, àti dídùn tàbí wíwú ibì kan pàtó lára wọn.} & Key: \emph{filariasis}; distractors: \emph{malaria}, \emph{pneumonia} & Key: source sentence; distractors: the malaria-symptom sentence and the malaria-check sentence supplied in the item key \\
Igbo--07 & \emph{IDA MGBE IDI IMME NWERE IKE IMERU NWA NAFO, YA MERE ODIMKPA KA ICHO NDOMODU DOKITAR OMEH} & Key: \emph{IDA}; distractors: \emph{Ututu}, \emph{na-edobe} & Key: source sentence; distractors: ``IDA na-edobe akwụkwọ ya nke ọma.'' and ``Ututu ọma, kedu ka ị mere?'' \\
\bottomrule
\end{tabularx}
\par\vspace{10pt}

\noindent
\scriptsize
\refstepcounter{table}\label{tab:recognition-failure-examples}
\textbf{Table~\thetable:} Concrete failure localization in the linked evaluation records. The table links tone, numeric, and clinical-term flags to recorded examples and message recognition among flagged outputs. Feedback prevalence uses the 365 combined feedback units; recovery values use the flagged-output subset from the 200-output recognition review. Issue flags can overlap.\par
\renewcommand{\arraystretch}{1.08}
\begin{tabularx}{0.98\textwidth}{@{}p{0.15\textwidth}p{0.18\textwidth}p{0.25\textwidth}X@{}}
\toprule
Issue & Combined feedback & Flagged-output recovery & Recorded example \\
\midrule
Tone / intonation & 112/365 (30.7\%) & 103 flagged; message exact 92/103 (89.3\%), 2 incorrect, 9 uncertain & Igbo A/B prompt \emph{Achọrọ m ịga ahịa.}: the review note states that the pronunciations were acceptable at the word level but the tonal pattern changed the intended meaning. \\
Dates / numbers & 25/365 (6.8\%) & 5 flagged; message exact 3/5 (60.0\%), 0 incorrect, 2 uncertain & Yoruba prompt mentioning \emph{COVID-19}: the note records repeated ``ní Nàìjíríà'' and an unclear realization of ``COVID-19.'' A separate Igbo numeric prompt contained ``38'' and ``42'' and was marked as incompletely synthesized. \\
Clinical terms & 33/365 (9.0\%) & 6 flagged; message exact 5/6 (83.3\%), 0 incorrect, 1 uncertain & Yoruba beetroot/iron/folate prompt: the note records that neither rendition made the English medical term sufficiently recognizable. The item-key example above shows the corresponding clinical-term distractor design using \emph{filariasis}, \emph{malaria}, and \emph{pneumonia}. \\
\bottomrule
\end{tabularx}
\end{strip}

\appendixSubsection{Generation time in the paired A/B sample}

The 525 completed A/B pairs contain 1,050 generation-time observations, 525 per model. Qwen3-TTS had a lower mean time in every language (Table~\ref{tab:appendix-operational-latency}); the largest difference was Hausa, 3.275 versus 8.319~s. These are times recorded for the paired evaluation outputs.

\begin{table}[!htb]
\centering
\scriptsize
\caption{Mean TTS generation time in the paired A/B sample. The A/B column gives completed comparisons; model-specific counts give linked latency-bearing outputs.}
\label{tab:appendix-operational-latency}
\renewcommand{\arraystretch}{1.05}
\begin{tabularx}{\columnwidth}{@{}X r r r r r@{}}
\toprule
Language & A/B pairs & Oute $n$ & Oute mean (s) & Qwen $n$ & Qwen mean (s) \\
\midrule
Hausa & 128 & 128 & 8.319 & 128 & 3.275 \\
Yoruba & 100 & 100 & 6.769 & 100 & 3.857 \\
Igbo & 132 & 132 & 3.596 & 132 & 2.866 \\
Nigerian Pidgin & 165 & 165 & 5.060 & 165 & 3.612 \\
Total / pooled mean & 525 & 525 & 5.812 & 525 & 3.389 \\
\bottomrule
\end{tabularx}
\end{table}

\FloatBarrier
\clearpage
\appendixSection{Blinded paired-evaluation instructions and response coding}

Listeners heard the two renditions under randomized, blinded paired labels. They were instructed to select A better or B better when one rendition was clearly better overall; both good when both were comparably acceptable as clear, accurate enough, natural enough, and coherent spoken realizations; and both bad when neither met that standard. A clear relative difference took precedence over the joint-acceptability options. The analysis restored model identity after the response was recorded. A decisive comparison is one in which a listener selected one system; both-good and both-bad responses remain in the full nominal outcome.

Written comments were attached to the completed pair judgment. The coding scheme retained pronunciation, tone or intonation, omissions or altered words, dates and numbers, clinical terms, code-switching, pacing, naturalness, and incomplete delivery as overlapping conditions. A comment could receive several codes.

\appendixSubsection{Review rubric and score anchors}

\begin{table}[!htb]
\centering
\small
\caption{Review rubric used for individual-output fidelity ratings. The full 1--5 reporting scale is shown; scores 2 and 4 are intermediate levels between the neighboring anchored descriptions.}
\label{tab:appendix-review-rubric}
\renewcommand{\arraystretch}{1.08}
\setlength{\tabcolsep}{3pt}
\begin{tabularx}{\columnwidth}{@{}>{\raggedright\arraybackslash}p{0.22\columnwidth}>{\raggedright\arraybackslash}p{0.18\columnwidth}X@{}}
\toprule
Dimension & Scale & Interpretation \\
\midrule
Accuracy & 1--5 & 1: unreliable or substantially incomplete; 2: substantially flawed with limited recoverable content; 3: mixed delivery with identifiable content; 4: mostly complete with minor errors; 5: complete and reliable intended sentence \\
Naturalness & 1--5 & 1: highly unnatural delivery; 2: noticeably effortful or uneven; 3: understandable but uneven; 4: generally fluent with minor prosodic issues; 5: fluent, appropriately paced delivery \\
Pronunciation & 1--5 & 1: frequent word or sound errors; 2: repeated errors affecting clarity; 3: mixed realization; 4: mostly clear with occasional errors; 5: clear language-appropriate realization \\
Date/number check & Categorical & Correct; unclear or reviewer disagreement; wrong or missing digits; no valid judgment \\
Medical-term fidelity & 1--5 & 1: term not recognizable; 2: weakly recognizable with substantial uncertainty; 3: partly recognizable or uncertain; 4: mostly recognizable with minor deviations; 5: correct and clearly recognizable term \\
\bottomrule
\end{tabularx}
\end{table}

\Needspace{8\baselineskip}
\appendixSection{Paired analysis and message-recovery accounting}

\appendixSubsection{Four-outcome and decisive preference counts}

\begin{figure}[t]
\centering
\includegraphics[width=\columnwidth]{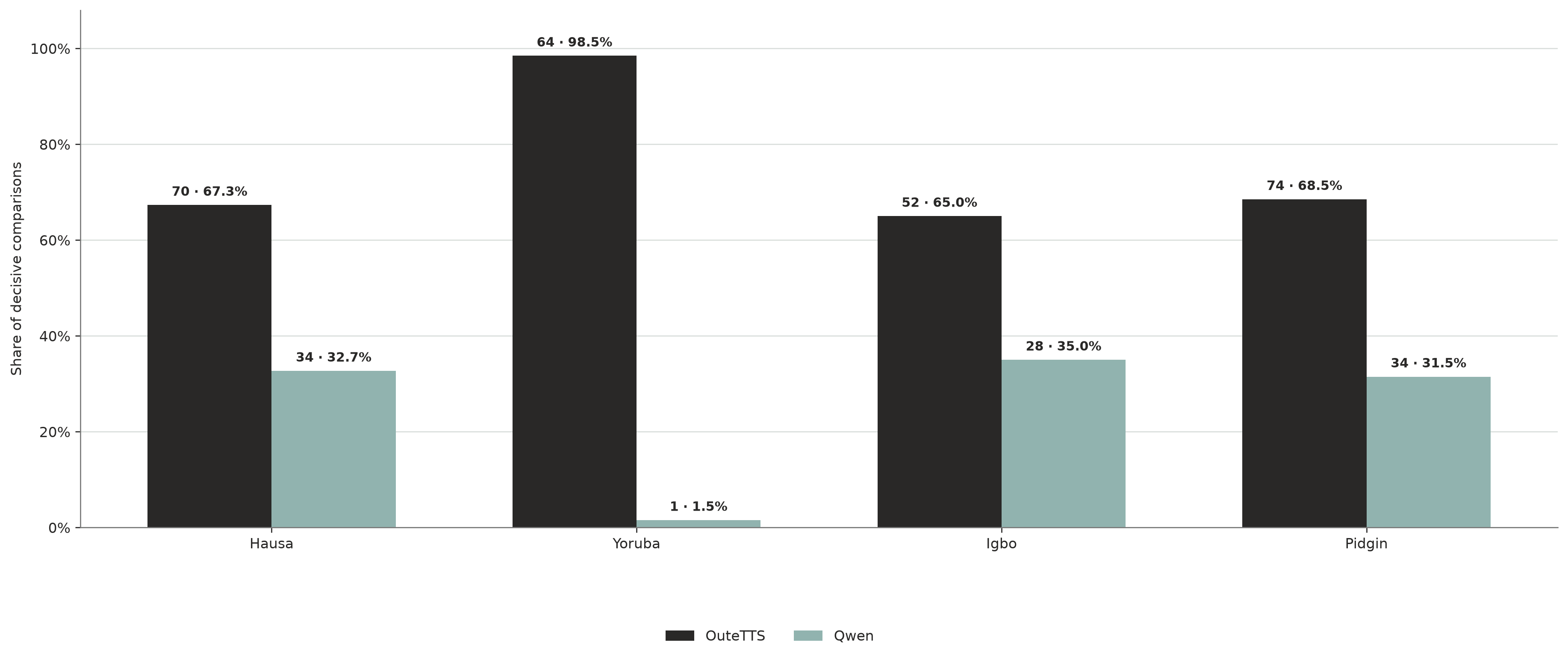}
\caption{Model preferences among decisive blinded paired judgments. Bars show the percentage of decisive judgments favoring OuteTTS or Qwen3-TTS in each language; labels give each system's win count and percentage. The denominator is the number of completed judgments in that language that selected either system after randomized A/B labels were mapped back to model identities.}
\label{fig:appendix-decisive-preference}
\end{figure}

Table~\ref{tab:appendix-four-outcome} and Fig.~\ref{fig:appendix-decisive-preference} give the four-way counts and decisive shares. The planned A/B totals were 150 Hausa, 100 Yoruba, 100 Igbo, and 150 Nigerian Pidgin: three assigned annotators in Hausa and Pidgin, two in Yoruba and Igbo, with a minimum target of 50 judgments each. The completed totals were 128, 100, 132, and 165.

\begin{table}[!htb]
\centering
\scriptsize
\caption{Four-outcome and decisive preference counts by language. The four outcome columns reconcile to 525 completed judgments. Shares divide each model's wins by the decisive total.}
\label{tab:appendix-four-outcome}
\setlength{\tabcolsep}{1.5pt}
\renewcommand{\arraystretch}{1.05}
\begin{tabularx}{\columnwidth}{@{}>{\raggedright\arraybackslash}p{0.25\columnwidth}*{8}{>{\centering\arraybackslash}X}@{}}
\toprule
Language & N & \shortstack{Oute\\wins} & \shortstack{Qwen\\wins} & \shortstack{Both\\good} & \shortstack{Both\\bad} & Dec. & \shortstack{Oute\\share} & \shortstack{Qwen\\share} \\
\midrule
Hausa & 128 & 70 & 34 & 14 & 10 & 104 & 67.3\% & 32.7\% \\
Yoruba & 100 & 64 & 1 & 0 & 35 & 65 & 98.5\% & 1.5\% \\
Igbo & 132 & 52 & 28 & 27 & 25 & 80 & 65.0\% & 35.0\% \\
Nigerian Pidgin & 165 & 74 & 34 & 32 & 25 & 108 & 68.5\% & 31.5\% \\
\midrule
Total (pooled) & 525 & 260 & 97 & 73 & 95 & 357 & 72.8\% & 27.2\% \\
\bottomrule
\end{tabularx}
\end{table}

\appendixSubsection{Exact recovery by language and system}

Two Hausa cells in Table~\ref{tab:message-recovery} have 24 answered outputs: OuteTTS complete message and Qwen3-TTS critical detail. Their missing counterparts affect the jointly answered pair totals in Table~\ref{tab:appendix-recovery-accounting}. The other language--system--question cells have 25 answers.

\appendixSubsection{Paired recovery outcomes and response accounting}

Table~\ref{tab:all-ab-outcomes-recovery} groups exact recovery by the earlier A/B judgment on each selected pair. Table~\ref{tab:appendix-recovery-accounting} gives the paired concordance and complete response categories, including unanswered items.

\begin{table}[!htb]
\centering
\setlength{\tabcolsep}{2pt}
\scriptsize
\caption{Exact critical-detail and complete-message recovery within all four recorded A/B outcome groups. Values are exact responses / answered outputs; the linked source-pair count is shown separately.}
\label{tab:all-ab-outcomes-recovery}
\renewcommand{\arraystretch}{1.05}
\begin{tabularx}{\columnwidth}{@{}>{\raggedright\arraybackslash}p{0.22\columnwidth}>{\centering\arraybackslash}p{0.10\columnwidth}*{4}{>{\centering\arraybackslash}X}@{}}
\toprule
A/B pair judgment & Pairs & \shortstack{OuteTTS\\detail} & \shortstack{Qwen\\detail} & \shortstack{OuteTTS\\message} & \shortstack{Qwen\\message} \\
\midrule
OuteTTS preferred & 48 & 45/48 (93.8\%) & 46/47 (97.9\%) & 44/48 (91.7\%) & 45/48 (93.8\%) \\
Qwen preferred & 24 & 19/24 (79.2\%) & 23/24 (95.8\%) & 12/23 (52.2\%) & 21/24 (87.5\%) \\
Both good & 8 & 7/8 (87.5\%) & 8/8 (100\%) & 6/8 (75.0\%) & 6/8 (75.0\%) \\
Both bad & 20 & 16/20 (80.0\%) & 20/20 (100\%) & 15/20 (75.0\%) & 19/20 (95.0\%) \\
\bottomrule
\end{tabularx}
\end{table}

\begin{table}[!htb]
\centering
\scriptsize
\caption{Pooled paired concordance among decisive A/B outcomes. Each block crosses exact recovery for the preferred system with exact recovery for the other system. The 72 decisive pairs contribute 71 jointly answered pairs to each question-specific block; one pair with a missing response is excluded from each block.}
\label{tab:appendix-paired-concordance}
\renewcommand{\arraystretch}{1.1}
\begin{tabular}{@{}lrrrr@{}}
\toprule
 & \multicolumn{2}{c}{Critical detail} & \multicolumn{2}{c}{Complete message} \\
 & \shortstack{Preferred\\exact} & \shortstack{Preferred\\non-exact} & \shortstack{Preferred\\exact} & \shortstack{Preferred\\non-exact} \\
\midrule
Other exact & 62 & 3 & 53 & 4 \\
Other non-exact & 5 & 1 & 11 & 3 \\
\bottomrule
\end{tabular}
\end{table}

Table~\ref{tab:appendix-recovery-accounting} reports the recovery results at both levels. Part A gives the complete pair-level comparison across the 100 source-linked pairs, including pairs where neither system was exact. Part B preserves planned, answered, correct, incorrect, uncertain, and missing output-level responses. In every Part B row, correct, incorrect, and uncertain counts sum to the answered count; the three answered-response percentages therefore reconstruct the full answered denominator, while missing responses are excluded.

\begin{table*}[t]
\centering
\scriptsize
\caption{Paired and output-level recovery accounting. Part A reports jointly answered pairs, exact-recovery concordance, discordant exact recoveries, neither-exact pairs, missing pairs, and the two-sided exact sign-test value. Part B reports output-level response categories. In Part A, “neither exact” includes non-exact and uncertain responses; in Part B, “incorrect” denotes an answered non-key alternative.}
\label{tab:appendix-recovery-accounting}
\renewcommand{\arraystretch}{1.04}
\setlength{\tabcolsep}{3pt}
\begin{tabularx}{0.98\textwidth}{@{}>{\raggedright\arraybackslash}p{0.14\textwidth} >{\raggedright\arraybackslash}p{0.14\textwidth} *{7}{>{\centering\arraybackslash}X}@{}}
\toprule
\multicolumn{9}{@{}l}{\textbf{Part A: paired recovery outcomes}} \\
\addlinespace[2pt]
Language & Outcome & \shortstack{Jointly\\answered} & \shortstack{Both\\exact} & \shortstack{Only Oute\\exact} & \shortstack{Only Qwen\\exact} & \shortstack{Neither\\exact} & \shortstack{Missing\\pair} & \shortstack{Sign-test\\$p$} \\
\midrule
Hausa & Critical detail & 24 & 20 & 0 & 3 & 1 & 1 & 0.250 \\
Hausa & Full message & 24 & 12 & 2 & 9 & 1 & 1 & 0.065 \\
Yoruba & Critical detail & 25 & 23 & 1 & 1 & 0 & 0 & 1.000 \\
Yoruba & Full message & 25 & 24 & 1 & 0 & 0 & 0 & 1.000 \\
Igbo & Critical detail & 25 & 17 & 0 & 8 & 0 & 0 & 0.008 \\
Igbo & Full message & 25 & 16 & 0 & 8 & 1 & 0 & 0.008 \\
Nigerian Pidgin & Critical detail & 25 & 25 & 0 & 0 & 0 & 0 & -- \\
Nigerian Pidgin & Full message & 25 & 21 & 1 & 0 & 3 & 0 & 1.000 \\
\addlinespace[3pt]
\midrule
\addlinespace[2pt]
\multicolumn{9}{@{}l}{\textbf{Part B: output-level response accounting}} \\
\addlinespace[2pt]
Language & System & Question & Planned & Answered & Correct & Incorrect & Uncertain & Missing \\
\midrule
Hausa & OuteTTS & Detail & 25 & 25 & 21 & 0 & 4 & 0 \\
Hausa & OuteTTS & Message & 25 & 24 & 14 & 3 & 7 & 1 \\
Hausa & Qwen3-TTS & Detail & 25 & 24 & 23 & 0 & 1 & 1 \\
Hausa & Qwen3-TTS & Message & 25 & 25 & 22 & 3 & 0 & 0 \\
Yoruba & OuteTTS & Detail & 25 & 25 & 24 & 0 & 1 & 0 \\
Yoruba & OuteTTS & Message & 25 & 25 & 25 & 0 & 0 & 0 \\
Yoruba & Qwen3-TTS & Detail & 25 & 25 & 24 & 0 & 1 & 0 \\
Yoruba & Qwen3-TTS & Message & 25 & 25 & 24 & 0 & 1 & 0 \\
Igbo & OuteTTS & Detail & 25 & 25 & 17 & 0 & 8 & 0 \\
Igbo & OuteTTS & Message & 25 & 25 & 16 & 0 & 9 & 0 \\
Igbo & Qwen3-TTS & Detail & 25 & 25 & 25 & 0 & 0 & 0 \\
Igbo & Qwen3-TTS & Message & 25 & 25 & 24 & 0 & 1 & 0 \\
Nigerian Pidgin & OuteTTS & Detail & 25 & 25 & 25 & 0 & 0 & 0 \\
Nigerian Pidgin & OuteTTS & Message & 25 & 25 & 22 & 0 & 3 & 0 \\
Nigerian Pidgin & Qwen3-TTS & Detail & 25 & 25 & 25 & 0 & 0 & 0 \\
Nigerian Pidgin & Qwen3-TTS & Message & 25 & 25 & 21 & 0 & 4 & 0 \\
\bottomrule
\end{tabularx}
\end{table*}

\appendixSubsection{Recovery response categories}

\begin{figure*}[t]
\centering
\includegraphics[width=0.92\textwidth]{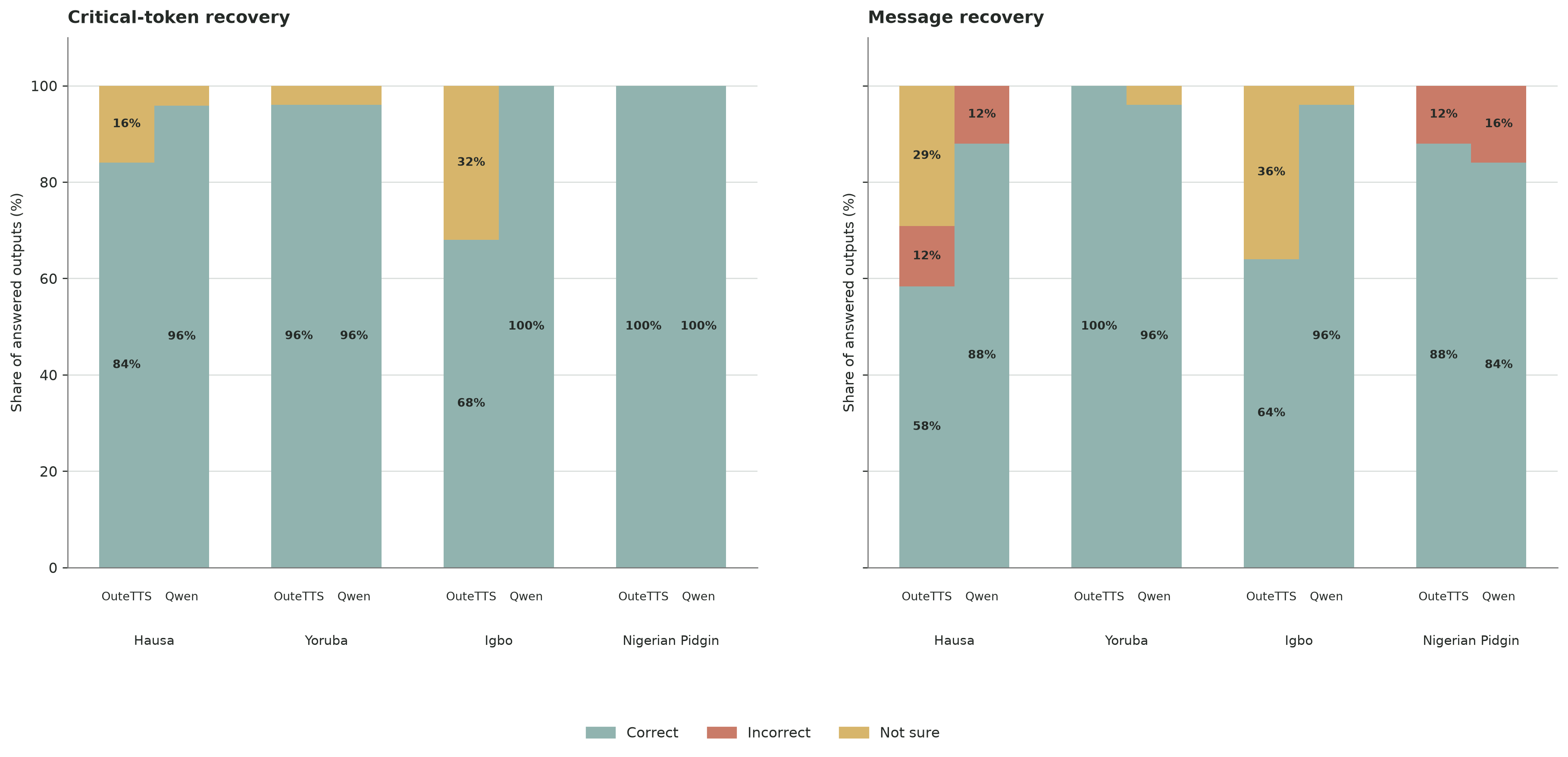}
\caption{Recovery response categories by language and model. Critical-detail and complete-message responses are separated into correct, incorrect, and uncertain categories. The figure uses teal for Correct, terracotta for Incorrect, and gold for Uncertain; missing responses are excluded from answered-output percentages, matching Table~\ref{tab:appendix-recovery-accounting}.}
\label{fig:appendix-recovery-breakdown}
\end{figure*}

Figure~\ref{fig:appendix-recovery-breakdown} decomposes the exact-recovery result into correct, incorrect, and uncertain responses. Missing responses remain outside answered-output percentages.

\appendixSection{Balanced fidelity and reviewer agreement}

\appendixSubsection{Content-stratified accuracy and reviewer signals}

Across the balanced tasks, date/number and clinic-record prompts drew the most message signals per output, while vaccine/abbreviation prompts drew the most delivery signals (Section~5.2, Table~\ref{tab:content-signals}).

\appendixSubsection{Content-critical fidelity checks}

The stress test included four date/number items and five medicine/vaccine/abbreviation items per language and system. The medical-term means in Table~\ref{tab:dimension-means} use 11 applicable outputs per model after adding two maternal-health, one clinic-record, and three local-form tasks. Nigerian Pidgin had two reviews for each of those 11 outputs, yielding 22 matched medical-term score rows but 11 output-level values. The two Hausa reviews contributed 15 matched medical-term score rows. One Igbo matched row lacks a pronunciation score; the balanced-review notes also contain ten medicine/vaccine/clinical-term theme mentions across the 200 outputs.
\appendixSubsection{Matched comparisons and same-output agreement}

Table~\ref{tab:appendix-matched-agreement} gives reviewer-matched model comparisons on health tasks and the overlap available for same-output agreement.

\begin{table}[!htb]
\centering
\scriptsize
\caption{Matched sample counts and reviewer overlap. Part A counts reviewer--language--task rows with scores for both systems after excluding ordinary English controls; the 22 Nigerian Pidgin medical-term rows correspond to 11 applicable outputs with two reviews each. Part B records shared-output coverage and matched medical-term score rows used for agreement analysis.}
\label{tab:appendix-matched-agreement}
\renewcommand{\arraystretch}{1.1}
\begin{tabularx}{\columnwidth}{@{}X r r r r r@{}}
\toprule
Outcome & Hausa & Yoruba & Igbo & \shortstack{Nigerian\\Pidgin} & Total \\
\midrule
Accuracy matched rows & 34 & 37 & 23 & 46 & 140 \\
Naturalness matched rows & 34 & 37 & 23 & 46 & 140 \\
Pronunciation matched rows & 34 & 37 & 22 & 46 & 139 \\
Medical-term matched rows & 18 & 19 & 11 & 22 & 70 \\
\midrule
Shared outputs with two reviews & 27 & 50 & 0 & 50 & 127 \\
Matched medical-term score rows & 15 & 16 & 0 & 22 & 53 \\
\bottomrule
\end{tabularx}
\end{table}

Exact agreement on shared outputs was 46/109 for accuracy, 35/109 for naturalness, 39/109 for pronunciation, and 22/53 for medical-term fidelity (Table~\ref{tab:appendix-interrater-agreement}). The pattern varied by language: accuracy agreement was 25.9\% in Hausa versus 48.0\% in Nigerian Pidgin, while Pidgin naturalness agreement was 24.0\%. Igbo outputs had one review each. Wilson intervals and mean absolute differences in the table use the original paired scores.

\begin{table}[!htb]
\centering
\scriptsize
\caption{Agreement on shared output ratings. Exact agreement compares the original paired scores; intervals are 95\% Wilson intervals and MAD is mean absolute difference.}
\label{tab:appendix-interrater-agreement}
\renewcommand{\arraystretch}{1.1}
\begin{tabularx}{\columnwidth}{@{}X r r r r@{}}
\toprule
Dimension & Paired outputs & Exact agreement & 95\% Wilson CI & MAD \\
\midrule
Accuracy & 109 & 46 (42.2\%) & [0.33, 0.52] & 0.82 \\
Naturalness & 109 & 35 (32.1\%) & [0.24, 0.41] & 0.98 \\
Pronunciation & 109 & 39 (35.8\%) & [0.27, 0.45] & 0.94 \\
Medical-term fidelity & 53 & 22 (41.5\%) & [0.29, 0.55] & 0.72 \\
\bottomrule
\end{tabularx}
\end{table}

\appendixSubsection{Reviewer-aware sensitivity and feedback models}

A repeated numerical rating is averaged within its recording for language-, model-, and content-level means. Each output contributes one value: a singly reviewed recording retains its score, while a doubly reviewed recording uses the arithmetic mean. The low-accuracy flag applies to that output-level value at 2.0 or below; ratings of 2 and 3 therefore yield 2.5 and are not flagged. Original reviewer entries support matched model contrasts and agreement on shared recordings.

Reviewer notes carry overlapping message signals (omissions, altered terms, numbers, code-switching) and delivery signals (pronunciation, tone, pacing, naturalness, truncation). An output contributes once to each recorded signal. For repeated categorical date/number checks, unanimous Correct, Wrong or missing digits, or No valid judgment ratings retain that category; mixed ratings or any Unclear rating map to Unclear or reviewer disagreement.

Matched model differences use task-cluster bootstrap intervals \cite{field2007}. The matched contrast is the mean OuteTTS-minus-Qwen3-TTS score across reviewer--language--task rows with both systems available. For each of 10,000 draws, the procedure samples the unique task identifiers with replacement, retains every matched reviewer row and output row belonging to each sampled task, recomputes the mean contrast, and takes the 2.5th and 97.5th percentiles; the reproducibility seed is 20261113 plus the number of task clusters. This resampling holds the observed reviewer assignments fixed and preserves the recorded crossed task--reviewer layout. After ordinary English controls are removed, at most 23 task clusters remain. The medical-term comparisons contain 11--22 matched reviewer rows by language, while each language still contributes 11 distinct applicable outputs. The resulting distributions are discrete finite-cluster sensitivity bounds, with potentially unstable or anti-conservative nominal coverage at these cluster counts.

The reviewer-aware sensitivity analysis is a Gaussian linear mixed-effects model with an identity link, applied to the 1--5 ratings as approximately continuous scores. Its base specification is $\mathrm{score} \sim \mathrm{system}+\mathrm{language}+\mathrm{content\ category}+\mathrm{reviewer}+(1\mid\mathrm{output})+(1\mid\mathrm{task})$. System-by-language and system-by-content-category terms were added in separate nested interaction models, with a combined interaction model retained for diagnostic comparison. Output and task entered as random intercepts: task category was the coarser fixed content factor, and task ID was the repeated-task and bootstrap unit. Task IDs were modeled as random deviations nested within the seven content strata. Reviewer was an observed fixed blocking adjustment for the assigned reviewer composition. Because reviewers were assigned within language, reviewer effects are nested within language and the language contrast remains tied to reviewer composition in a stratum with one assigned reviewer. The output intercept is a design-level adjustment for repeated ratings, with output-level variance interpreted cautiously for singly reviewed recordings.

The retained specifications used rank-revealing treatment coding and omitted unsupported aliased terms. Diagnostic fits completed successfully, but the model is exploratory. In particular, 73 of 200 outputs have one rating, most remaining outputs have two, task IDs are nested within content category, and reviewer assignment is nested within language. Output-level variance and residual variance can therefore be weakly identified or approach a boundary, while reviewer and language effects remain tied to the recorded assignment structure. Reviewer effects, variance components, and interaction tests are interpreted as sensitivity quantities. The same analysis is repeated on health-information tasks after removing ordinary controls. Exploratory binary feedback models use logistic regression with system, language, task category, and reviewer as fixed effects and output-cluster bootstrap intervals. All models retain the reviewer and recording units used to form their outcomes.

The exploratory models estimate model-associated odds for common recorded conditions after adjustment for language, task category, and reviewer. The Gaussian mixed-effects summaries in Table~\ref{tab:appendix-sensitivity-model} use the specification above; the feedback-condition models in Table~\ref{tab:appendix-feedback-models} use logistic regression with output-cluster bootstrap intervals.

\begin{table}[!htb]
\centering
\scriptsize
\caption{Reviewer-aware sensitivity model summaries. Scores are treated as approximately continuous 1--5 outcomes; variance shares are the fitted output, task, and residual components.}
\label{tab:appendix-sensitivity-model}
\renewcommand{\arraystretch}{1.08}
\begin{tabularx}{\columnwidth}{@{}X r r r X@{}}
\toprule
Rating & $n$ & \shortstack{System$\times$\!language\\$p$} & \shortstack{System$\times$\!content\\$p$} & Variance share (output / task / residual) \\
\midrule
Accuracy & 309 & 0.849 & $<0.001$ & 22.1 / 22.2 / 55.7\% \\
Naturalness & 309 & 0.052 & $<0.001$ & 0.0 / 12.1 / 87.9\% \\
Pronunciation & 306 & 0.436 & $<0.001$ & 13.7 / 8.9 / 77.4\% \\
Medical-term fidelity & 141 & 0.186 & 0.054 & 18.3 / 0.0 / 81.7\% \\
\bottomrule
\end{tabularx}
\end{table}

\begin{table}[!htb]
\centering
\scriptsize
\caption{Exploratory feedback-condition models. Odds ratios compare Qwen3-TTS with OuteTTS after adjustment; intervals use output-cluster bootstrap resampling.}
\label{tab:appendix-feedback-models}
\renewcommand{\arraystretch}{1.08}
\begin{tabularx}{\columnwidth}{@{}X X X@{}}
\toprule
Condition & Model-specific flagged records & Adjusted Qwen odds ratio [95\% interval] \\
\midrule
Pronunciation & 53/327 overall; OuteTTS 24/164 (14.6\%); Qwen3-TTS 29/163 (17.8\%) & 1.30 [0.69, 2.74] \\
Clinical terms & 27/327 overall; OuteTTS 14/164 (8.5\%); Qwen3-TTS 13/163 (8.0\%) & 0.92 [0.31, 2.58] \\
Dates and numbers & 50/327 overall; OuteTTS 28/164 (17.1\%); Qwen3-TTS 22/163 (13.5\%) & 0.60 [0.20, 1.61] \\
Naturalness & 22/327 overall; OuteTTS 9/164 (5.5\%); Qwen3-TTS 13/163 (8.0\%) & 1.57 [0.56, 4.96] \\
\bottomrule
\end{tabularx}
\end{table}

\appendixSection{Qualitative coding and additional cases}

\appendixSubsection{Coding scheme and comment sources}

\begin{figure}[t]
\centering
\includegraphics[width=\columnwidth]{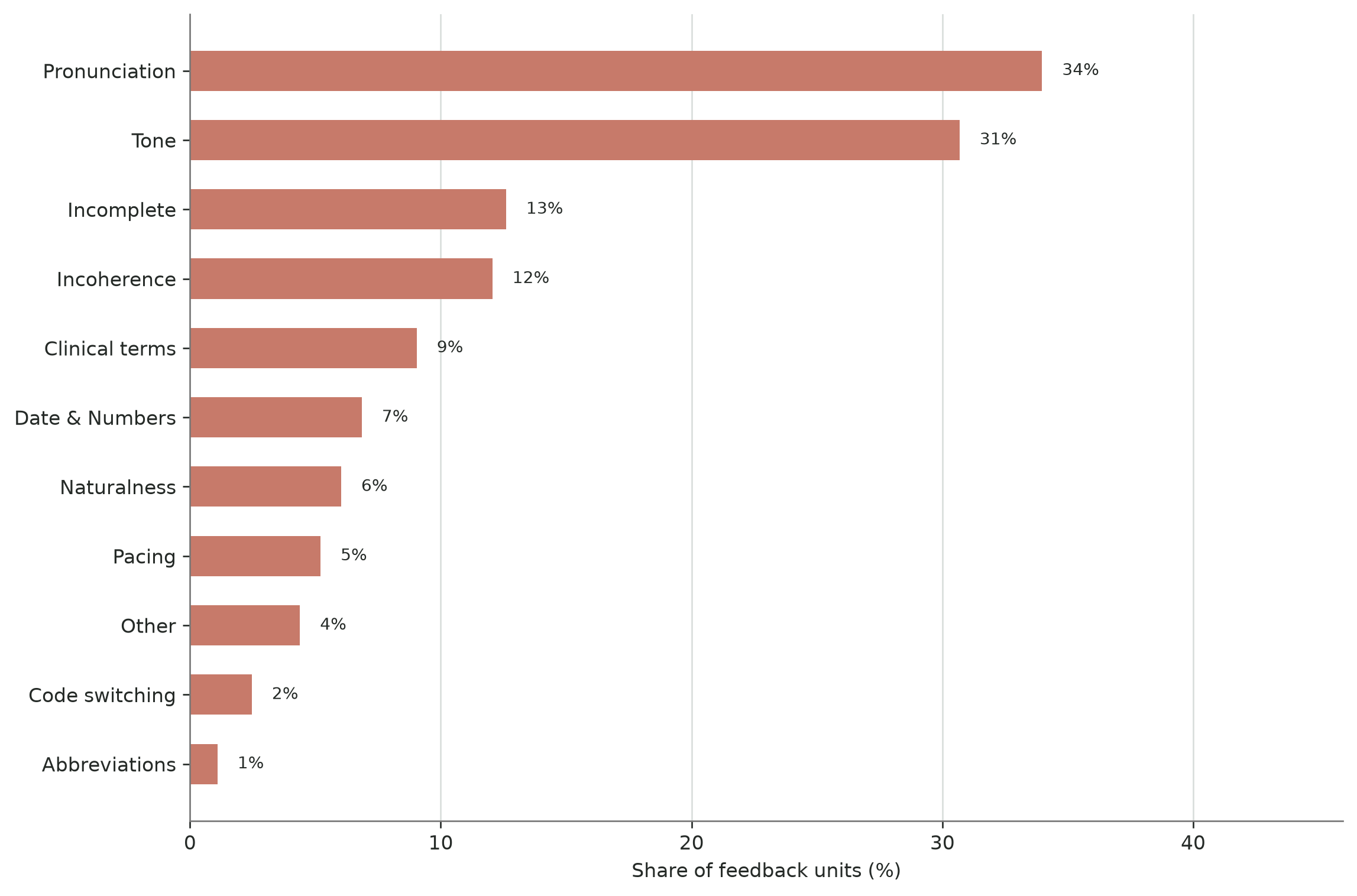}
\caption{Conditions flagged via feedback across the 365 combined feedback units: 165 free-form balanced-review note records and 200 structured recovery trials. Flags are non-exclusive; each bar reports the percentage of all 365 units carrying that condition.}
\label{fig:feedback-conditions}
\end{figure}

Table~\ref{tab:appendix-feedback-themes} counts 357 nonempty comments attached to completed A/B judgments: 11 Hausa, 62 Yoruba, 120 Igbo, and 164 Nigerian Pidgin. The separate output-level feedback in Figs.~\ref{fig:feedback-profile} and~\ref{fig:feedback-conditions} consists of 165 balanced-review notes, collapsed from 215 overlapping coded theme rows, and 200 structured recovery trials. Each of these 365 units was attributed to one model output after scoring. Codes captured delivery (pronunciation, naturalness, accent, pacing, pauses, intonation) and message content (omissions, altered words, dates, numbers, abbreviations, clinical terms, code-switching, incomplete output). A unit could receive several codes.

\appendixSubsection{Feedback themes by language}

Table~\ref{tab:appendix-feedback-themes} summarizes the written pair comments by language. Table~\ref{tab:appendix-additional-cases} lists specific output-level omissions and pronunciations alongside content-stratum signals.

\begin{table}[!htb]
\centering
\scriptsize
\caption{Recorded A/B feedback themes by language. Counts are the exact written-comment totals attached to completed pair judgments: 11 Hausa, 62 Yoruba, 120 Igbo, and 164 Nigerian Pidgin, for 357 comments overall. Themes are non-exclusive, and these comments are pair-level records.}
\label{tab:appendix-feedback-themes}
\renewcommand{\arraystretch}{1.1}
\begin{tabularx}{\columnwidth}{@{}l r X@{}}
\toprule
Language & Comments & Dominant documented themes \\
\midrule
Hausa & 11 & Pronunciation and phoneme accuracy; question intonation; omissions or poor audibility \\
Yoruba & 62 & Completeness and poor endings; mixed-language and technical terms; pronunciation; naturalness; pacing \\
Igbo & 120 & Pronunciation and naturalness; flow and pacing; clarity; tone and meaning; completeness \\
Nigerian Pidgin & 164 & Naturalness and human-like delivery; pronunciation and intelligibility; intonation and accent; completeness and timing; local vocabulary and grammar \\
Total & 357 & Written comments linked to completed blinded A/B judgments \\
\bottomrule
\end{tabularx}
\end{table}

\appendixSubsection{Additional documented cases}

\begin{table}[!htb]
\centering
\scriptsize
\caption{Additional documented fidelity cases from the output-level extraction. Signals are output--model--task cells and may overlap.}
\label{tab:appendix-additional-cases}
\renewcommand{\arraystretch}{1.1}
\begin{tabularx}{\columnwidth}{@{}p{0.28\columnwidth} r X@{}}
\toprule
Case & Cells & Recorded finding \\
\midrule
Dates and numbers & 32 & 20 message signals; 15 low accuracy scores \\
Clinic-record language & 8 & 6 message signals; 4 low accuracy scores \\
Vaccines and abbreviations & 24 & 14 delivery signals; 5 message signals \\
Anti-D immunoglobulin & 1 & Omitted in one Yoruba OuteTTS medicines output \\
Hepatitis B & 1 & Inaccurate in one Nigerian Pidgin OuteTTS vaccines output \\
Rotavirus & 1 & Unclear or muffled in one Yoruba OuteTTS vaccines output \\
Type B & 1 & ``Type B'' omitted in one Yoruba Qwen3-TTS vaccines output \\
Code-switching and local forms & 88 & 22 message signals; 28 delivery signals \\
\bottomrule
\end{tabularx}
\end{table}

\end{document}